%% file: main.tex
\ifdefined\pdfminorversion\pdfminorversion=7\fi
\documentclass[10pt,twocolumn,letterpaper]{article}
\usepackage[pagenumbers]{cvpr}
\input{preamble}

\usepackage{array,placeins}
\usepackage{flushend}
\definecolor{cvprblue}{rgb}{0.21,0.49,0.74}
\usepackage[pagebackref,breaklinks,colorlinks,allcolors=cvprblue]{hyperref}
\def\confName{CVPR}
\def\confYear{2027}
\title{Cross-Terrain VLA: Vision-Language-Action Learning for\\Coordinated Quadrupedal Mobile Manipulation across Terrains}
\input{authors}
\hypersetup{pdftitle={Cross-Terrain VLA: Vision-Language-Action Learning for Coordinated Quadrupedal Mobile Manipulation across Terrains},pdfauthor={Yunpeng Wang, Zhuorui Yao, Zhongze Wu, Hongyan Xu, Yichao Cao, Keke Huang, Shan You, Xiu Su}}
\begin{document}
\setcounter{dbltopnumber}{3}
\maketitle
\input{layout}
\input{sec/0_abstract}
\input{sec/1_introduction}
\def\methodfiguresearly{}
\input{sec/2_related_work}
\input{sec/3_method}
\input{sec/4_experiments}
\input{sec/5_discussion}
\par\pagebreak
\clearpage
\flushbottom
\section*{LLM Usage Statement}
\looseness=-1
OpenAI Codex assisted in preparing the manuscript, including drafting and revising selected passages, editing figure captions, checking reference consistency, refining the layout, and writing plotting scripts using author-supplied statistics. The authors reviewed and verified all AI-assisted content. They take full responsibility for the \mbox{accuracy and integrity of the final manuscript.}

{\small
\hyphenation{Proceedings}
\bibliographystyle{ieeenat_fullname}
\bibliography{references}
}
\end{document}

%% file: preamble.tex
\usepackage[T1]{fontenc}
\usepackage{graphicx}
\usepackage{amsmath,amssymb}
\usepackage{booktabs}
\usepackage{multirow}
\usepackage{tabularx}
\usepackage{xcolor}
\usepackage{microtype}
\usepackage{enumitem}
\usepackage{algorithm}
\usepackage{algpseudocode}
\usepackage{needspace}
\usepackage{stfloats}

\DeclareMathOperator*{\argmax}{arg\,max}
\makeatletter
\newcommand{\oursrowshade}{\leavevmode\rlap{\color{black!5}%
  \rule[-\dp\@arstrutbox]{\textwidth}{\dimexpr\ht\@arstrutbox+\dp\@arstrutbox\relax}}}
\newcommand{\compactparagraph}{\@startsection{paragraph}{4}{\z@}%
 {5pt plus 1pt minus 1pt}{-1em}{\normalfont\normalsize\bfseries}}
\makeatother

%% file: authors.tex
\author{%
\begin{tabular}[t]{@{}c@{\qquad}c@{\qquad}c@{\qquad}c@{}}
 Yunpeng Wang$^{1}$ & Zhuorui Yao$^{1}$ & Zhongze Wu$^{1}$ & Hongyan Xu$^{1}$\\[0.12em]
 Yichao Cao$^{1}$ & Keke Huang$^{1}$ & Shan You$^{2}$ & Xiu Su$^{1}$\\[0.35em]
 \multicolumn{4}{c}{\normalsize $^{1}$Central South University \qquad $^{2}$ACE Robotics}
\end{tabular}}

%% file: layout.tex
\flushbottom
\setlength{\textfloatsep}{6pt plus 1pt minus 1pt}
\setlength{\dbltextfloatsep}{8pt plus 1pt minus 1pt}
\setlength{\dblfloatsep}{8pt plus 1pt minus 1pt}

\setlength{\floatsep}{6pt plus 1pt minus 1pt}

%% file: sec/0_abstract.tex
\begin{abstract}
Quadrupedal mobile manipulation on stairs and ramps requires coordinated
body placement and arm motion. Traversable terrain can restrict the arm
workspace, while arm motion changes support demands. Terrain must therefore
inform joint task-action generation as well as locomotion command tracking.
We present \textbf{Cross-Terrain VLA} for language-conditioned retrieval,
transport, and object interaction, using terrain geometry as shared context
for locomotion and manipulation. Adaptive terrain-clue extraction uses depth and proprioception
to select height-map regions and aggregate their features. Locomotion and
manipulation experts combine these clues with semantic context through
joint attention and synchronized flow prediction. Terrain-curriculum
reinforcement learning supports execution under terrain and mounted-arm
variation. We introduce \textbf{QuadArmBench}, spanning 86 simulated and
physical tasks across eight quadruped--arm embodiments.
Cross-Terrain VLA achieves 53.2\% success on uneven terrain, compared with
18.3\% for MolmoAct2. Tool-delivery success reaches 55\%, versus 15\% for
MolmoAct2. Across three physical tasks, it achieves 48/60 successes
(80.0\%), compared with 33/60 (55.0\%) for MolmoAct2. Ablations favor
adaptive terrain extraction and cross-expert communication.
Code and QuadArmBench will be released.
\end{abstract}

%% file: sec/1_introduction.tex
\section{Introduction}
\label{sec:intro}
\begin{figure*}[t]
 \centering
 \includegraphics[width=\textwidth]{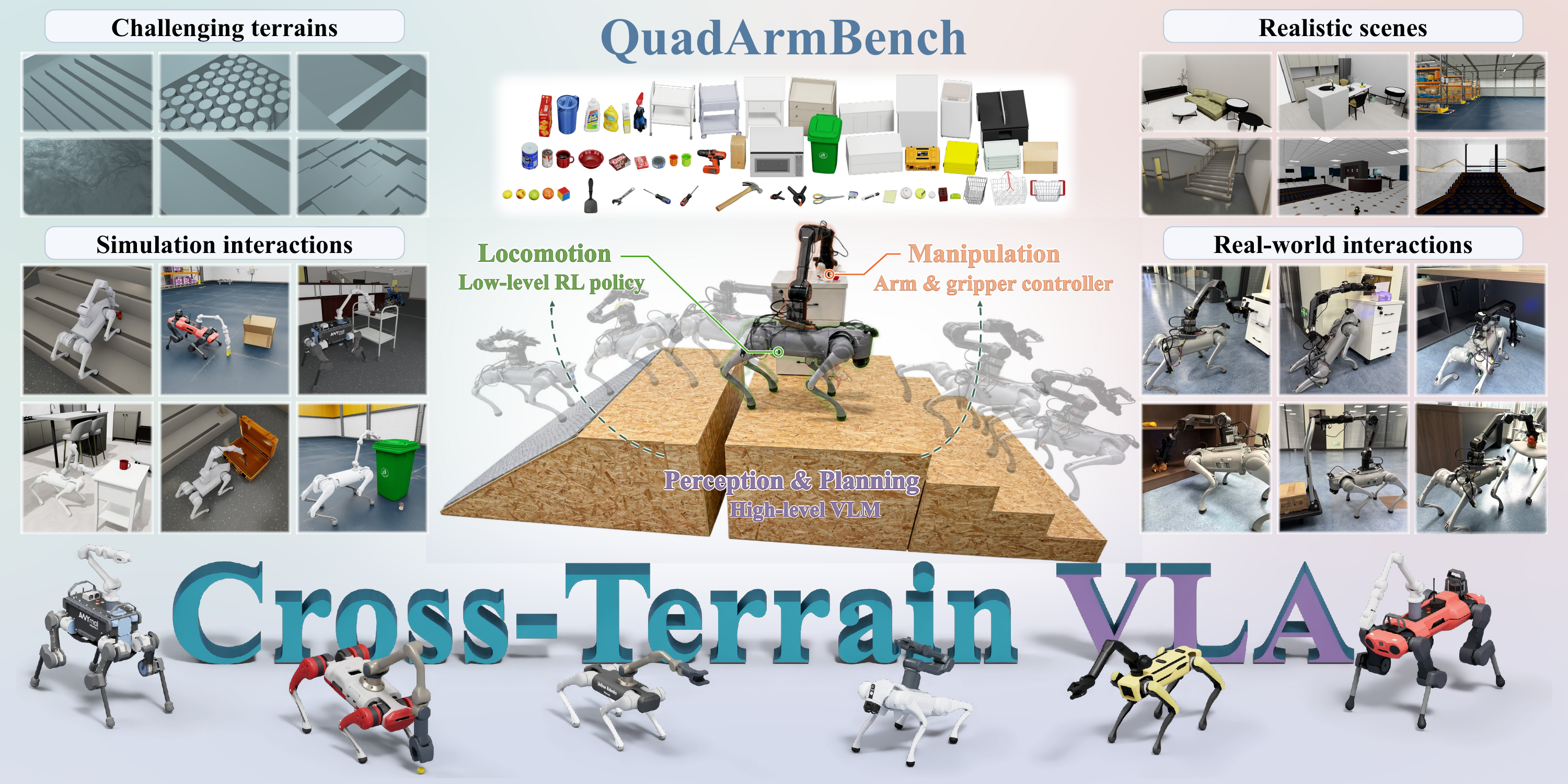}
 \caption{\textbf{Cross-terrain visual loco-manipulation.}
 An arm-equipped quadruped combines task understanding, body placement,
 terrain traversal, and object interaction. Uneven support changes both
 the feasibility of locomotion and the arm's usable workspace. Examples include
 object retrieval from steps and tool delivery across ramps.}
 \label{fig:motivation}
\end{figure*}

A quadruped that can climb a staircase may still struggle to retrieve
an object from the landing (Fig.~\ref{fig:motivation}). A stable stance
can leave the object out of reach, while extending the arm or carrying
a load changes the support the robot needs. The robot must coordinate
its stance and arm motion from approach to release.

Legged systems coordinate body and arm motion~\cite{alma,vbc,deepwbc,roboduet}
and use perceptive controllers to adapt to uneven terrain~\cite{miki2022,tawbc}.
ODYSSEY~\cite{odyssey} combines language planning with terrain-aware
whole-body control. Robot transformers and open vision--language--action
(VLA) models provide semantic task priors~\cite{rt1,rt2,openvla,pi05}.
Diffusion, flow, and world--action models extend action
generation~\cite{diffusionpolicy,pi0,awomo}.
AC-DiT~\cite{acdit} uses base motion to predict whole-body actions.

As the robot approaches an object, a fixed terrain crop can miss
surfaces that matter for support and reach~\cite{miki2022,taga}.
Since arm motion also affects balance~\cite{deepwbc,roboduet},
the policy needs local geometry when choosing body and arm
actions, before the controller begins tracking them.

\textbf{Cross-Terrain VLA} uses depth and proprioception to select
a region of the local height map. Locomotion and manipulation
experts attend to the selected geometry, vision--language features,
and each other's actions to predict synchronized commands.
We train the locomotion controller with reinforcement learning (RL)
across a curriculum of terrains and arm motions. It tracks body
commands while separate controllers move the arm and gripper.

\textbf{QuadArmBench} complements cross-robot datasets~\cite{oxe}
with eight terrain types, ten scenes, over 100 assets, and 86 tasks
(80 simulated and six physical) across eight quadruped--arm embodiments.
Cross-Terrain VLA achieves 68.4\% success on level ground and 53.2\%
on uneven terrain, exceeding MolmoAct2 by 17.6 and 34.9 percentage
points, respectively. The gains are 35 points for parcel delivery and 40 for tool
delivery. On three physical tasks, our policy succeeds in 80.0\% of
trials, compared with 55.0\% for MolmoAct2.

\Needspace{4\baselineskip}
We make four contributions.
\begin{itemize}[leftmargin=*,nosep]
 \item We propose \textbf{Cross-Terrain VLA} to coordinate locomotion
 and manipulation across terrains using vision--language context
 and adaptive terrain clues.
 \item We design a terrain encoder that learns from depth and
 proprioception where to sample the height map and how to aggregate
 its geometric features.
 \item We develop locomotion and manipulation experts that jointly predict
 synchronized action chunks through structured attention and flow matching.
 \item We introduce \textbf{QuadArmBench}, with 86 tasks across eight
 quadruped--arm embodiments, to evaluate traversal, loaded transport,
 and manipulation on changing terrain.
\end{itemize}

%% file: sec/2_related_work.tex
\section{Related Work}
\label{sec:related}
\paragraph{Legged loco-manipulation and whole-body control.}
Model-based controllers~\cite{alma} and unified RL policies~\cite{deepwbc}
coordinate the legs and arm of a mobile manipulator.
RoboDuet~\cite{roboduet} couples locomotion and manipulation policies
to track 6D end-effector poses over a large workspace.
Visual control~\cite{vbc} and grasp-aware reachability~\cite{quadwbg}
extend the manipulation workspace. UMI on Legs~\cite{umionlegs} and
LocoPilot~\cite{locopilot} connect task commands to mobile execution.

Perceptive controllers adapt locomotion to local terrain
geometry~\cite{miki2022,tawbc,multiterrain}. State-dependent height
sampling~\cite{taga} and deformable elevation encoding~\cite{delta2026}
let the controller focus on terrain relevant to the robot's motion.
For manipulation, the choice of stance also determines which objects
the arm can reach. Our task policy selects a region of the height map
to predict body and arm commands together. The locomotion controller
tracks the body commands using separate height samples around the
stance and swing feet.

\ifdefined\methodfiguresearly
\input{figures/method_plate}
\fi

\compactparagraph{Embodied task policies and action coordination.}
Both OpenVLA~\cite{openvla} and Octo~\cite{octo} are generalist robot policies.
Dita~\cite{dita} scales generative action prediction.
Pretrained policies such as $\pi_{0.5}$~\cite{pi05},
GR00T N1.7~\cite{grootn17}, WALL-OSS 0.5~\cite{walloss05}, and
LingBot-VLA 2.0~\cite{lingbotvla2} support downstream adaptation.
X-VLA~\cite{xvla} studies cross-embodiment control,
Xiaomi-Robotics-1~\cite{xr1} scales robot pretraining, and
MolmoAct2~\cite{molmoact2} incorporates action reasoning.
World--action models add predictive representations~\cite{mobilewam,decowam}.

Mobile manipulation policies span wheeled~\cite{momanipvla} and
humanoid~\cite{wholebodyvla} platforms. For quadrupeds,
ODYSSEY~\cite{odyssey} combines language planning with terrain-aware
whole-body control. AC-DiT~\cite{acdit} conditions manipulation on base
motion. Other approaches coordinate actions through foundation
models~\cite{falcon}, intent~\cite{incom}, perception
alignment~\cite{mopa}, or joint attention~\cite{mmabc}.
In Cross-Terrain VLA, the locomotion and manipulation experts
share semantic and terrain features. At each step of flow integration,
each expert also attends to the other stream's current action sequence.
The two experts can thus refine body velocity commands and arm targets
together while retaining separate command spaces.

\compactparagraph{Data and benchmarks for quadrupedal manipulation.}
Open X-Embodiment~\cite{oxe} and DROID~\cite{droid} broaden robot and
scene diversity. Habitat~\cite{habitat2,habitat3},
BEHAVIOR-1K~\cite{behavior1k}, RoboCasa365~\cite{robocasa365}, and
MobileManiBench~\cite{mobilemanibench} expand household task evaluation.
Resources for quadrupeds include demonstrations~\cite{human2locoman},
dynamic grasping benchmarks~\cite{dqbench}, and quadruped--arm simulation
support~\cite{robocasa365}.

QuadArmBench covers 86 simulated and physical tasks across eight
quadruped--arm embodiments. In the tool delivery task, for example,
the robot must retain its grasp as it crosses a ramp and place the
tool from a stable stance. We measure partial progress by the fraction
of stages completed across approach, acquisition, transport, and
release. A successful trial requires the robot to complete all four
stages and remain stable after release.

%% file: figures/method_plate.tex
\begin{figure*}[!t]
 \centering
 \includegraphics[pagebox=cropbox,width=\linewidth]{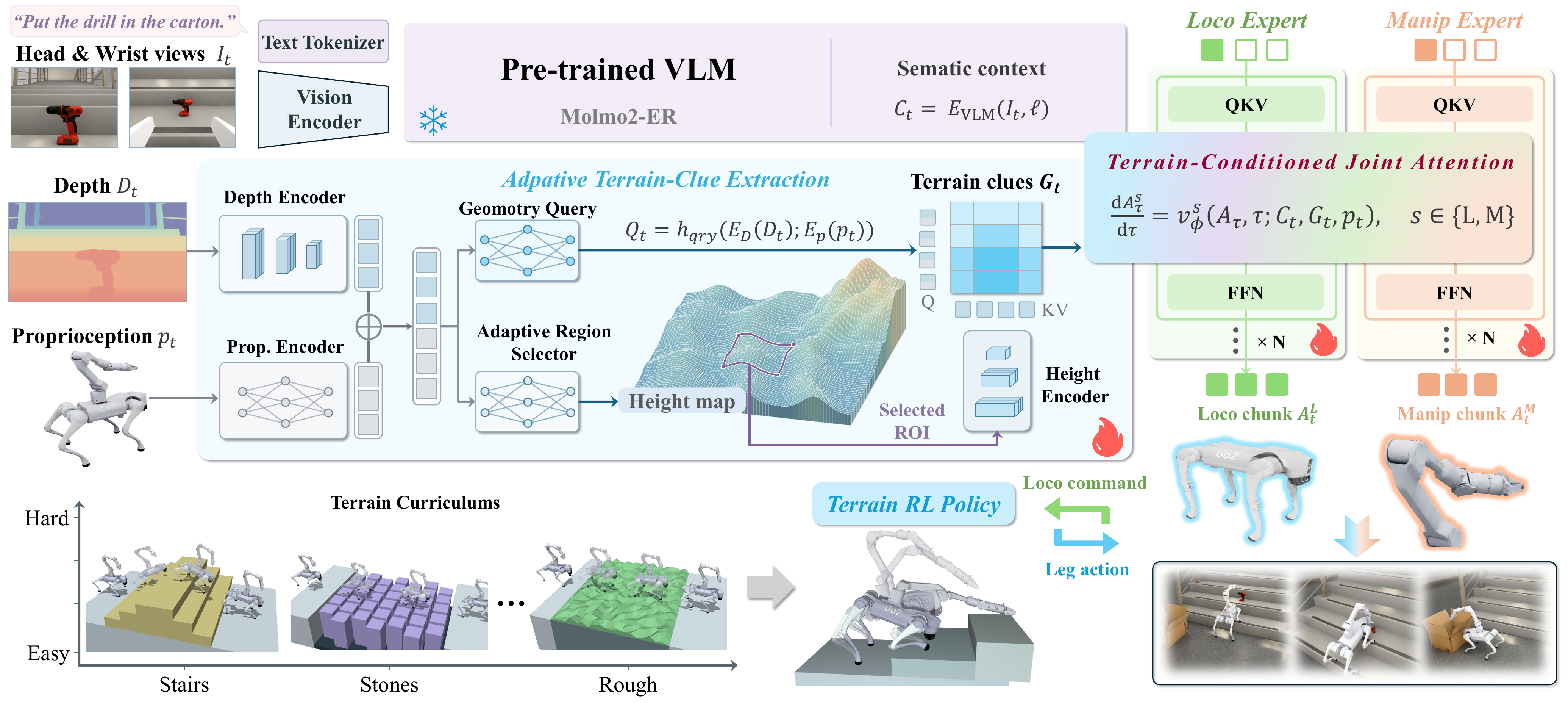}
 \caption{\textbf{Framework of the proposed Cross-Terrain VLA.}
 Adaptive terrain-clue extraction uses depth and proprioception to select
 local regions and aggregate geometric features. Terrain clues and
 vision--language context condition coupled locomotion and manipulation
 experts that predict synchronized action chunks through masked joint
 attention. A terrain-curriculum RL controller observes terrain and arm state to
 execute locomotion commands under changing support, while the arm and
 gripper controllers track manipulation targets.}
 \label{fig:framework}

\end{figure*}

%% file: sec/3_method.tex
\ifdefined\methodfiguresearly\else
\input{figures/method_plate}
\fi
\section{Method}
\label{sec:method}
\setcounter{topnumber}{1}
\subsection{Problem definition}
Language-conditioned quadrupedal mobile manipulation on uneven terrain
requires coordinated body and arm motion. The world-frame end-effector
pose follows from the body transform and arm forward kinematics:
\begin{equation}
 {}^{\mathrm W}T_{\mathrm{ee},t}
 ={}^{\mathrm W}T_{\mathrm B,t}\,
 {}^{\mathrm B}T_{\mathrm{ee}}(\mathbf q_t^{\mathrm{arm}}).
 \label{eq:body-arm}
\end{equation}
$\mathrm W,\mathrm B$ denote world and body frames. Terrain restricts
stance and arm workspace; arm extension and loads alter support demands.
Both streams must adapt to local, partially observed terrain geometry
throughout task execution.

At time $t$, inputs are instruction $\ell$, RGB views $I_t$, depth $D_t$,
a gravity-aligned height map $H_t$, and proprioceptive history $p_t$.
For $s\in\{\mathrm L,\mathrm M\}$, aligned chunks
$A_t^s=[a_{t+i}^s]_{i=0}^{N-1}\in\mathbb R^{N\times d_s}$ use distinct command spaces:
\begin{equation}
 A_t=[A_t^{\mathrm L},A_t^{\mathrm M}],\quad
 \begin{cases}
 a_t^{\mathrm L}=[v_x,v_y,\omega_z,\theta],\\
 a_t^{\mathrm M}=[\mathbf q^{\mathrm{arm}},g].
 \end{cases}
 \label{eq:action}
\end{equation}
Locomotion specifies planar velocity, yaw rate, and terrain-relative
pitch offset; manipulation specifies absolute arm targets and gripper
aperture. Both aligned action chunks follow a joint policy conditioned
on these observations:
\begin{equation}
 (A_t^{\mathrm L},A_t^{\mathrm M})
 \sim\pi_\phi(\,\cdot\mid I_t,\ell,D_t,H_t,p_t).
 \label{eq:joint-policy}
\end{equation}
Paired command prefixes execute before re-observation.

\subsection{Framework overview}
Visual--language semantics and adaptive terrain clues jointly condition
locomotion and manipulation (Fig.~\ref{fig:framework}):
\begin{equation}
 C_t=E_{\mathrm{VLM}}(I_t,\ell),\qquad
 G_t=E_{\mathrm{TC}}(D_t,H_t,p_t).
 \label{eq:contexts}
\end{equation}
$E_{\mathrm{TC}}$ denotes terrain-clue extraction
(Sec.~\ref{sec:terrain-clues}). Both contexts condition locomotion and
manipulation fields that evolve one joint noisy state of paired action chunks:
\begin{equation}
 \frac{\mathrm d A_\tau^s}{\mathrm d\tau}
 =v_\phi^s(A_\tau,\tau;C_t,G_t,p_t),\quad s\in\{\mathrm L,\mathrm M\}.
 \label{eq:denoise}
\end{equation}
Joint attention couples specialized heads; motor and arm/gripper
controllers execute paired outputs. Algorithms~\ref{alg:training}
and~\ref{alg:inference} summarize training and execution.

\Needspace{8\baselineskip}
\subsection{Adaptive terrain-clue extraction}
\label{sec:terrain-clues}
Depth and proprioception form the joint feature
\begin{equation}
 f_t=[E_D(D_t);E_P(p_t)].
 \label{eq:terrain-input}
\end{equation}
The Geometry Query Generator maps $f_t$ to queries $Q_t$; the
\mbox{Adaptive Region Selector} chooses the crop center:
\begin{equation}
 \begin{aligned}
 R_t&=\operatorname{Crop}\!\left(H_t,\sigma(h_{\mathrm{sel}}(f_t))\right),\\
 Q_t&=h_{\mathrm{qry}}(f_t).
 \end{aligned}
 \label{eq:region}
\end{equation}
Bilinear sampling over a fixed metric extent propagates action
gradients to the crop center. Height and position features encode the
selected patch for aggregation:
\begin{equation}
 G_t=\operatorname{MHA}\!\left(Q_t,E_H(R_t),E_H(R_t)\right).
 \label{eq:terrain}
\end{equation}
Map validity and age accompany observations; invalid cells are masked,
with a missing-geometry token for unsupported crops.
Figure~\ref{fig:terrain-mask}(c,d) contrasts depth sensing with
state-dependent geometry selection over a local height map~\cite{taga}.

\input{figures/terrain_details}
\input{algorithms/inference}

\subsection{Terrain-guided loco--manip action experts}
\label{sec:coupled-experts}
\paragraph{Joint attention.}
Each stream embeds noisy actions, shared flow time, temporal positions,
and proprioception. Each expert reads semantic context, terrain clues, and both action streams
from joint key/value banks~\cite{mopa,mmabc}:
\begin{equation}
 \begin{aligned}
 K&=[K_C;K_G;K_{\mathrm L};K_{\mathrm M}],\\
 V&=[V_C;V_G;V_{\mathrm L};V_{\mathrm M}].
 \end{aligned}
 \label{eq:context-banks}
\end{equation}
The mask $\mathcal B^s$ assigns zero to visible links and $-\infty$
otherwise. Attention computes weights, then aggregates values:
\begin{equation}
 \begin{aligned}
 \alpha^s&=\operatorname{softmax}\!\left(
 Q^s K^\top/\sqrt d+\mathcal B^s\right),\\
 Y^s&=\alpha^s V.
 \end{aligned}
 \label{eq:joint-attention}
\end{equation}
Stream-specific projections, residual updates, and feed-forward layers
map $Y^s$ to $v_\phi^s$ in Eq.~\eqref{eq:denoise}. Contexts stay fixed
during integration; their encoders receive training gradients.

\paragraph{Terrain access and temporal structure.}
Loco-only Terrain Conditioning (LTC) exposes $G_t$ directly to locomotion;
Loco--Manip Terrain Conditioning (LMTC) exposes it to both streams
(Fig.~\ref{fig:terrain-mask}(a,b); $\mathrm V,\mathrm T$ denote $C_t,G_t$).
Semantic and inter-expert links remain, giving LTC indirect arm access
to terrain through the locomotion stream.

Chunks have equal near/far blocks. Same-block cross-stream attention is
bidirectional; far queries read near actions, but not conversely. The near
block includes a state token outside its action-step count. Masks set within-chunk links; real-time
chunking~\cite{rtc,trainingrtc} predicts during execution.

\paragraph{Synchronized prediction.}
Independent noise initializes the coupled action streams in
Eq.~\eqref{eq:denoise}. At shared flow time,
\begin{equation}
 A_t^s=\epsilon^s+
 \int_0^1 v_\phi^s(A_\tau,\tau;C_t,G_t,p_t)\,\mathrm d\tau,
 \quad A_0^s=\epsilon^s.
 \label{eq:flow-inference}
\end{equation}
Both fields read the same pre-update state; synchronized endpoints
supply a shared execution prefix.

\subsection{Terrain-curriculum reinforcement learning}
\label{sec:terrain-control}
\ifdefined\methodfiguresearly
\input{tables/quadarmbench_main}

\gdef\benchmarktablesplaced{}
\fi
At step $k$, the motor observes $a_t^{\mathrm L}$, proprioception with
arm state, and support/swing terrain $H_k^{\mathrm{local}}$.
PD control tracks the motor's leg-joint position references~\cite{locopilot}:
\begin{equation}
 \begin{aligned}
 q^{\mathrm{leg},*}_k&=\pi_\psi(a_t^{\mathrm L},p_k,H_k^{\mathrm{local}}),\\
 \tau_k^{\mathrm{leg}}&=K_p(q^{\mathrm{leg},*}_k-q^{\mathrm{leg}}_k)
 -K_d\dot q^{\mathrm{leg}}_k.
 \end{aligned}
 \label{eq:executor}
\end{equation}
Arm/gripper controllers track $a_t^{\mathrm M}$ in parallel. The motor's
pitch reference combines the terrain orientation estimated from the
local map with the commanded pitch offset:
\[
 \theta_k^{\mathrm{ref}}=\theta^{\mathrm{terrain}}(H_k^{\mathrm{local}})+\theta_t.
\]

\Needspace{5\baselineskip}
The motor reward groups tracking and stability terms:
\begin{equation}
 \begin{aligned}
 r_k={}&r_{\mathrm{track},k}+\lambda_c r_{\mathrm{clear},k}
 +\lambda_b r_{\mathrm{balance},k}\\
 &-\lambda_p c_{\mathrm{contact},k}-\lambda_e c_{\mathrm{effort},k}.
 \end{aligned}
 \label{eq:reward}
\end{equation}
Tracking scores velocity, yaw rate, and pitch; clearance uses local
heights; balance scores attitude and height. Penalties cover non-foot
contacts, effort, and action changes.

Traversal outcomes adjust terrain difficulty across stairs, stones, and
rough terrain. Training also varies mounted-arm posture/motion, inertia,
and friction. Motor terrain input is independent of the task-level
terrain crop $R_t$.

\Needspace{8\baselineskip}
\subsection{Training objectives}
\label{sec:objectives}
\paragraph{Motor pretraining.}
PPO optimizes motor parameters in Eq.~\eqref{eq:executor} using the
grouped reward in Eq.~\eqref{eq:reward}:
\begin{equation}
 \psi^*=\argmax_\psi\ \mathbb E_{\pi_\psi}
 \biggl[\sum_{k\geq0}\gamma^k r_k\biggr].
 \label{eq:rl}
\end{equation}
We freeze motor parameters $\psi^*$ during demonstration collection and task-policy learning
(Algorithm~\ref{alg:training}).

\paragraph{Task-policy learning.}
For paired demonstrations $A_*=[A_*^{\mathrm L},A_*^{\mathrm M}]$, draw
$\tau\sim\mathcal U[0,1]$ and independent $\epsilon^s\sim\mathcal N(0,I)$.
The flow path and target velocity are respectively
\begin{equation}
 \begin{aligned}
 A_\tau^s&=(1-\tau)\epsilon^s+\tau A_*^s,\\
 U_*^s&=\frac{\mathrm d A_\tau^s}{\mathrm d\tau}=A_*^s-\epsilon^s.
 \end{aligned}
 \label{eq:flow-path}
\end{equation}
\Needspace{6\baselineskip}
This target supervises Eq.~\eqref{eq:denoise}. For valid action indices
$\Omega$, with $u_{*,i}^s$ the $i$th row of $U_*^s$, each stream uses
\begin{equation}
 \mathcal L_s(\phi)=\mathbb E\!\left[
 \frac{\sum_{i\in\Omega}
 \|v_{\phi,i}^s(A_\tau,\tau)-u_{*,i}^s\|_2^2}
 {|\Omega|d_s}\right].
 \label{eq:stream-loss}
\end{equation}
Conditioning is $(C_t,G_t,p_t)$; expectation covers demonstrations,
flow time, and noise. Padding is excluded through $\Omega$, with
$|\Omega|=N$ when every action step is valid.

Terrain-clue extraction and both experts minimize
\begin{equation}
 \mathcal L_{\mathrm{act}}(\phi)
 =\lambda_{\mathrm L}\mathcal L_{\mathrm L}(\phi)
 +\lambda_{\mathrm M}\mathcal L_{\mathrm M}(\phi).
 \label{eq:flow}
\end{equation}
$|\Omega|d_s$ normalizes horizon and action dimension. Gradients update
both experts and the terrain heads through Eqs.~\eqref{eq:region}--\eqref{eq:terrain};
the pretrained motor $\psi^*$ stays fixed.
\ifdefined\methodfiguresearly
\input{figures/benchmark_tasks}
\gdef\benchmarktasksplaced{}
\fi

%% file: figures/terrain_details.tex
\begin{figure}[t]
 \centering
 \includegraphics[width=\columnwidth]{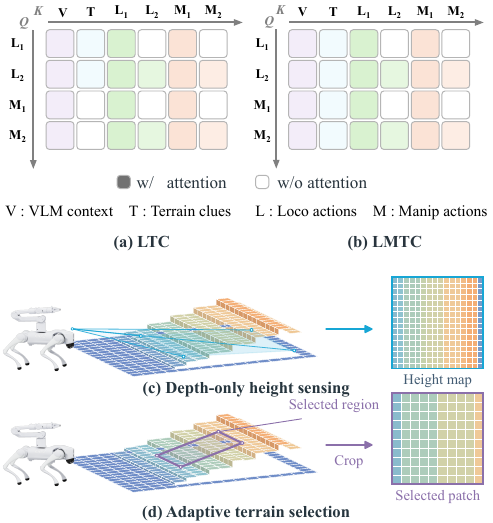}
 \caption{\textbf{Terrain selection and expert access.}
 (a,b) LTC and LMTC differ in direct arm--terrain access
 (colored cells: visible links; rows: queries; columns: keys/values).
 (c,d) Depth sensing and adaptive region selection use the same height map.}
 \label{fig:terrain-mask}
 \label{fig:heightmap-schemes}
\end{figure}

%% file: algorithms/inference.tex
\begin{figure}[t]
\begin{minipage}{\columnwidth}
\captionsetup{type=algorithm,position=top,font=normalsize,labelfont=bf,labelformat=default,name=Algorithm,labelsep=space,justification=raggedright,singlelinecheck=false,hypcap=false,skip=3pt}
\makeatletter
\def\theHALG@line{\thealgorithm.\arabic{ALG@line}}
\makeatother
\hrule
\captionof{algorithm}{Training Stage}
\label{alg:training}
\small
\begin{algorithmic}[1]
\Require Task suite, initialized task policy $\phi$ and motor $\psi$
\State Train $\psi$ with PPO by Eqs.~\eqref{eq:reward}, \eqref{eq:rl}; freeze $\psi^*$
\State Collect paired demonstrations $\mathcal D$ using $\psi^*$
\While{task-policy training is active}
 \State Sample observations and paired chunks $A_*$ from $\mathcal D$
 \State Form $C_t,G_t$ by Eqs.~\eqref{eq:contexts}, \eqref{eq:terrain}
 \State Draw shared $\tau$ and independent $\epsilon^{\mathrm L},\epsilon^{\mathrm M}$
 \State Form $A_\tau,U_*$ by Eq.~\eqref{eq:flow-path}
 \State Update $\phi$ to minimize $\mathcal L_{\mathrm{act}}$ in Eq.~\eqref{eq:flow}
\EndWhile
\end{algorithmic}
\par\smallskip\hrule\medskip
\normalsize
\captionof{algorithm}{Inference Stage}
\label{alg:inference}
\small
\begin{algorithmic}[1]
\Require Learned $\phi$, frozen motor $\psi^*$, prefix $h\leq N$
\While{the task is active}
 \State Observe $(I_t,\ell,D_t,H_t,p_t)$; form $C_t,G_t$
 \State Draw independent $A_0^{\mathrm L},A_0^{\mathrm M}\sim\mathcal N(0,I)$
 \State Integrate Eq.~\eqref{eq:denoise} jointly to $\tau=1$
 \For{$i=0,\ldots,h-1$}
  \State Track paired $a_{t+i}^{\mathrm L},a_{t+i}^{\mathrm M}$ with the motor
  \Statex \hspace{\algorithmicindent}\hspace{\algorithmicindent}in Eq.~\eqref{eq:executor} and arm/gripper controllers
 \EndFor
 \State $t\gets t+h$; refresh observations
\EndWhile
\end{algorithmic}
\par\smallskip\hrule
\end{minipage}
\end{figure}

%% file: tables/quadarmbench_main.tex
\input{tables/quadarmbench_level}
\input{tables/quadarmbench_uneven}

%% file: tables/quadarmbench_level.tex
\begin{table*}[t]
\centering
\caption{\textbf{Level-ground evaluation on QuadArmBench.}
PS/SR (\%, $\uparrow$) for 10 tasks per category, with 50 rollouts per task
for each of three random seeds. Ours reports mean $\pm$ SD; Avg. averages
four categories. All methods share low-level controllers.}
\label{tab:level-ground}
\begingroup
\small
\newcommand{\scorestd}[2]{#1{\normalfont\footnotesize\color{black!65}\,$\pm$\,#2}}
\newcommand{\beststd}[2]{\textcolor{red}{\textbf{#1}}{\normalfont\footnotesize\color{black!65}\,$\pm$\,#2}}
\setlength{\tabcolsep}{1.1pt}
\renewcommand{\arraystretch}{1.12}
\begin{tabular*}{\textwidth}{@{}>{\raggedright\arraybackslash}p{3.3cm}@{\extracolsep{\fill}}*{10}{c}@{}}
\toprule
\multirow{2}{*}{Method}
 & \multicolumn{2}{c}{Transfer}
 & \multicolumn{2}{c}{Sort}
 & \multicolumn{2}{c}{Floor Pick}
 & \multicolumn{2}{c}{Shelf Pick}
 & \multicolumn{2}{c}{Avg.}\\
\cmidrule(lr){2-3}\cmidrule(lr){4-5}\cmidrule(lr){6-7}\cmidrule(lr){8-9}\cmidrule(lr){10-11}
 & PS & SR & PS & SR & PS & SR & PS & SR & PS & SR\\
\midrule
AC-DiT~\cite{acdit} & 46.2 & 34.1 & 32.5 & 22.3 & 25.7 & 16.8 & 17.4 & 9.7 & 30.4 & 20.7\\
WALL-OSS 0.5~\cite{walloss05} & 61.8 & 51.2 & 46.4 & 35.3 & 39.2 & 27.1 & 29.5 & 19.3 & 44.2 & 33.2\\
X-VLA~\cite{xvla} & 53.6 & 42.3 & 37.4 & 26.1 & 31.8 & 20.5 & 22.6 & 12.8 & 36.4 & 25.4\\
Xiaomi-Robotics-1~\cite{xr1} & 60.1 & 49.7 & 49.3 & 37.2 & 35.6 & 24.4 & 27.8 & 17.7 & 43.2 & 32.2\\
$\pi_{0.5}$~\cite{pi05} & 71.4 & 62.3 & 59.6 & 49.5 & 52.1 & 40.2 & 43.7 & 31.9 & 56.7 & 46.0\\
GR00T N1.7~\cite{grootn17} & 69.2 & 59.4 & 57.2 & 46.7 & 48.6 & 36.5 & 40.4 & 29.6 & 53.9 & 43.0\\
LingBot-VLA 2.0~\cite{lingbotvla2} & 73.5 & 64.2 & 61.9 & 51.8 & 54.4 & 42.3 & 46.2 & 34.4 & 59.0 & 48.2\\
MolmoAct2~\cite{molmoact2} & 75.6 & 66.7 & 64.2 & 54.0 & 57.1 & 45.2 & 49.8 & 37.1 & 61.7 & 50.8\\
\oursrowshade\textbf{Ours (LTC)} & \scorestd{88.4}{1.4} & \beststd{79.2}{1.8} & \scorestd{79.5}{1.9} & \scorestd{69.6}{2.2} & \beststd{71.8}{2.5} & \scorestd{61.5}{2.7} & \scorestd{65.1}{2.8} & \scorestd{55.4}{3.1} & \scorestd{76.2}{1.6} & \scorestd{66.4}{1.9}\\
\oursrowshade\textbf{Ours (LMTC)} & \beststd{89.6}{1.2} & \scorestd{78.7}{1.5} & \beststd{82.4}{1.6} & \beststd{72.1}{1.9} & \scorestd{71.2}{2.1} & \beststd{64.8}{2.4} & \beststd{69.4}{2.4} & \beststd{58.1}{2.7} & \beststd{78.2}{1.4} & \beststd{68.4}{1.7}\\
\bottomrule
\end{tabular*}
\endgroup
\end{table*}

%% file: tables/quadarmbench_uneven.tex
\begin{table*}[t]
\centering
\caption{\textbf{Uneven-terrain evaluation on QuadArmBench.}
PS/SR (\%, $\uparrow$) for 10 tasks per category, with 50 rollouts per task
for each of three random seeds. Ours reports mean $\pm$ SD; Avg. averages
four categories. All methods share the same low-level controllers.}
\label{tab:uneven-terrain}
\begingroup
\small
\newcommand{\scorestd}[2]{#1{\normalfont\footnotesize\color{black!65}\,$\pm$\,#2}}
\newcommand{\beststd}[2]{\textcolor{red}{\textbf{#1}}{\normalfont\footnotesize\color{black!65}\,$\pm$\,#2}}
\setlength{\tabcolsep}{1.1pt}
\renewcommand{\arraystretch}{1.12}
\begin{tabular*}{\textwidth}{@{}>{\raggedright\arraybackslash}p{3.3cm}@{\extracolsep{\fill}}*{10}{c}@{}}
\toprule
\multirow{2}{*}{Method}
 & \multicolumn{2}{c}{Stair Transfer}
 & \multicolumn{2}{c}{Stair Fetch}
 & \multicolumn{2}{c}{Ramp Delivery}
 & \multicolumn{2}{c}{Split-Level Pick}
 & \multicolumn{2}{c}{Avg.}\\
\cmidrule(lr){2-3}\cmidrule(lr){4-5}\cmidrule(lr){6-7}\cmidrule(lr){8-9}\cmidrule(lr){10-11}
 & PS & SR & PS & SR & PS & SR & PS & SR & PS & SR\\
\midrule
$\pi_{0.5}$~\cite{pi05} & 25.8 & 17.1 & 24.6 & 16.3 & 22.3 & 14.0 & 20.5 & 12.4 & 23.3 & 15.0\\
GR00T N1.7~\cite{grootn17} & 25.1 & 16.7 & 23.5 & 15.5 & 21.8 & 13.4 & 19.7 & 11.8 & 22.5 & 14.3\\
WALL-OSS 0.5~\cite{walloss05} & 22.8 & 14.2 & 21.6 & 13.5 & 19.4 & 11.6 & 17.8 & 10.2 & 20.4 & 12.4\\
LingBot-VLA 2.0~\cite{lingbotvla2} & 27.5 & 19.2 & 26.1 & 17.8 & 24.5 & 16.4 & 22.8 & 14.5 & 25.2 & 17.0\\
MolmoAct2~\cite{molmoact2} & 28.9 & 20.5 & 27.7 & 19.4 & 25.8 & 17.6 & 24.1 & 15.8 & 26.6 & 18.3\\
\oursrowshade\textbf{Ours (LTC)} & \scorestd{65.2}{2.8} & \scorestd{55.1}{3.3} & \scorestd{62.5}{3.2} & \scorestd{51.7}{3.8} & \scorestd{59.4}{3.5} & \scorestd{48.6}{4.1} & \scorestd{56.8}{4.0} & \scorestd{45.1}{4.6} & \scorestd{61.0}{2.4} & \scorestd{50.1}{2.9}\\
\oursrowshade\textbf{Ours (LMTC)} & \beststd{68.4}{2.3} & \beststd{58.2}{2.8} & \beststd{65.7}{2.7} & \beststd{54.6}{3.2} & \beststd{62.7}{3.0} & \beststd{51.9}{3.6} & \beststd{59.8}{3.5} & \beststd{48.3}{4.0} & \beststd{64.2}{2.0} & \beststd{53.2}{2.5}\\
\bottomrule
\end{tabular*}
\endgroup
\end{table*}

%% file: figures/benchmark_tasks.tex
\begin{figure*}[t]
 \centering
 \includegraphics[width=\textwidth]{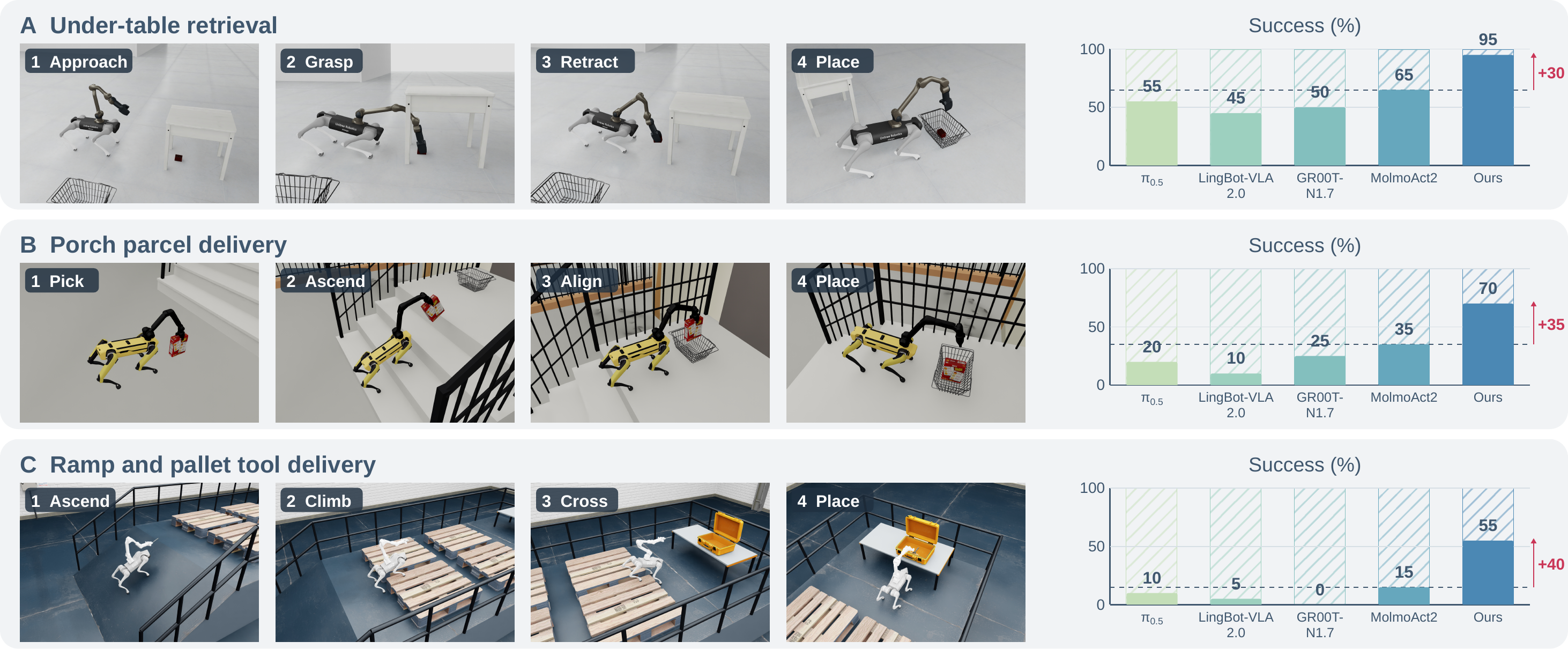}
 \caption{\textbf{Cross-embodiment evaluation on QuadArmBench.}
 From top to bottom: Aliengo, Spot, and Go2. Each row shows four task stages
 and success rates over 20 rollouts per task for top-performing methods
 fine-tuned on data from the corresponding embodiment.}
 \label{fig:quadarmbench-tasks}
\end{figure*}

%% file: sec/4_experiments.tex
\ifdefined\methodfiguresearly\newpage\fi
\section{Experiments}
\label{sec:experiments}
\setcounter{topnumber}{1}
\renewcommand{\textfraction}{0.01}
\renewcommand{\bottomfraction}{0.95}
\subsection{Experimental setup}
\compactparagraph{Data, training, and execution.}
We collect 50 successful demonstrations per task. Simulated trajectories
are planned using cuRobo and an agent policy; physical demonstrations
are collected through gamepad teleoperation.
All level-ground tasks share one policy; uneven-terrain tasks share
another. Starting from pretrained Molmo2-ER weights~\cite{molmoact2},
supervised fine-tuning runs for 50k updates with a global batch size of 64 on eight NVIDIA
A800 GPUs. RL training and inference evaluation use four NVIDIA RTX
4090 GPUs. Our physical platform combines a Unitree Go2 quadruped
with an AgileX PiPER arm, using front/wrist D435 cameras and L1 LiDAR.
The action chunk size is 32. Commands (4D locomotion, 7D arm/gripper)
are executed at 50\,Hz; the motor outputs twelve leg-joint targets.

\suppressfloats[t]
\input{figures/lidar_reconstruction}

\Needspace{5\baselineskip}
\compactparagraph{Benchmark and metrics.}
QuadArmBench has 80 simulated tasks in four level-ground and four
uneven-terrain categories (ten tasks each), plus six physical tasks.
Methods share demonstrations and paired resets, with 50 rollouts per
simulated task per seed (three random seeds). Progress Score (PS) is the
percentage of completed stages: approach, acquisition, transport, and
release. Success Rate (SR) requires all four stages and a stable terminal
state. Falls, drops, prohibited collisions, interventions, and timeouts
are failures. Category scores pool tasks and seeds; Avg. averages four
categories. Ours reports category-level standard deviations across the three random seeds.

\compactparagraph{Motor training.}
We vary terrain input (Vision/Blind) and arm motion (Dynamic/Static).
All four settings use three random seeds,
4,096 environments, and 12,000 PPO updates. Vision actors receive 63 height queries.
Blind actors retain privileged critics. Dynamic varies arm motion,
while Static fixes a random pose per episode. Transfer uses 200 paired
cases per setting and motion. Traverse and Hold each use a separate
200-case suite.

\compactparagraph{Real-LiDAR reconstruction.}
We align self-filtered \mbox{LiDAR} scans using robot poses and fuse
successive scans in a gravity-aligned local frame. The resulting
height map fills gaps in individual scans (Fig.~\ref{fig:lidar-heightmap}(b--d)).

\input{figures/experiment_panels}
\gdef\experimentpanelsplaced{}
\input{figures/realworld_demo}
\gdef\realworldtableplaced{}
\subsection{Main experiments on QuadArmBench}
\ifdefined\benchmarktablesplaced\else
\input{tables/quadarmbench_main}
\fi
\ifdefined\benchmarktasksplaced\else
\input{figures/benchmark_tasks}
\fi
\compactparagraph{Comparison protocol.}
All methods in Tables~\ref{tab:level-ground}--\ref{tab:uneven-terrain},
including supervised fine-tuning baselines and locally trained AC-DiT, share the arm
controller and motor (actor-blind on level ground, terrain-aware on uneven terrain).

\compactparagraph{Level-ground manipulation.}
LMTC averages 78.2\% PS and 68.4\% SR (Table~\ref{tab:level-ground}),
exceeding MolmoAct2 by 16.5 and 17.6 percentage points, respectively.

SR gains are larger for Floor Pick (19.6 points) and Shelf Pick
(21.0) than for Transfer (12.0), suggesting better coordination of
stance and arm reach. Across categories, LMTC achieves higher mean SR than LTC
(68.4\% versus 66.4\%) but trails slightly on Transfer (78.7\% versus 79.2\%).

\compactparagraph{Uneven-terrain coordination.}
LMTC reaches 53.2\% SR versus MolmoAct2's 18.3\%
(Table~\ref{tab:uneven-terrain}). The 34.9-point gain exceeds the
17.6-point level-ground gain. Gains span all four
categories, including Stair Transfer (58.2\% versus 20.5\%) and
Split-Level Pick (48.3\% versus 15.8\%). The larger gain on uneven terrain
shows the value of terrain context when support changes during manipulation.

\compactparagraph{Evaluation across embodiments.}
Figure~\ref{fig:quadarmbench-tasks} evaluates three task--embodiment pairs
after embodiment-specific supervised fine-tuning (20 rollouts per task). Ours reaches
95, 70, and 55\% SR versus 65, 35, and 15\% for the best baseline. Porch and ramp-and-pallet delivery gain 35 and 40 points,
supporting coordinated traversal and transport.

\subsection{Ablation studies}
\label{sec:pilot}
\compactparagraph{Terrain representation and expert coordination.}
Removing terrain clues (Table~\ref{tab:ablation}) reduces SR by 11.7 points
on level ground and 31.7 on uneven terrain, where terrain constrains traversal and reach.
Without clues, expert attention is similar (Fig.~\ref{fig:query-attention}). With clues, locomotion focuses
on support geometry and manipulation on the interaction region.
Fixed regions disable adaptive cropping; State-independent Queries
replace $Q_t$ with global trainable $Q_0$, retaining
adaptive ROIs. Their uneven-terrain SR drops of 17.6 and 21.8 points
support adaptive selection and observation-conditioned aggregation.
LTC limits direct $G_t$ access to locomotion, retaining cross-expert links.
LMTC gains 2.0 and 3.1 SR points on level and uneven terrain, favoring
direct terrain input to both experts.
Masking only cross-expert action attention reduces SR by
27.8 and 29.4 points, respectively. Both experts still share
$C_t,G_t$, temporal structure, and flow time. The drop suggests
that exchanging action states improves coordination beyond shared perception.

\input{figures/rl_factorial}
\gdef\motorfigureplaced{}
\input{tables/deployment_results}

\gdef\motortablesplaced{}
\compactparagraph{Motor perception and arm motion.}
\ifdefined\motorfigureplaced\else
\input{figures/rl_factorial}
\fi
Vision advances further through the curriculum than Blind under the shared
budget (Fig.~\ref{fig:rl-factorial}(a)). Vision--Dynamic retains 59.3\% SR
at maximal difficulty (b). Thus, terrain input aids curriculum
progression and traversal.
Vision--Dynamic leads Hold, Forward, and Side SR (c).
Table~\ref{tab:motor-summary} reports mean$\pm$SD across three motor-training seeds.
Terrain input and Dynamic training gain 7.9 and 6.4 SR points on average.
Blind--Dynamic's Side exception (59.0\% versus 60.0\%) and round-stones
failure (d) suggest that motor training during arm motion benefits from explicit terrain information.

\suppressfloats[t]
\setcounter{topnumber}{1}
\ifdefined\motortablesplaced\else
\setcounter{table}{4}\input{tables/motor_tracking}
\fi

\Needspace{3\baselineskip}
\compactparagraph{Motor tracking.}
We assess motor tracking at rest and during base motion
(Table~\ref{tab:motor-tracking}). Stand still/Move use zero/nonzero base
commands. We report base-command MAEs
$e_x,e_y,e_\omega$ (m/s, m/s, rad/s), world-frame Euclidean position error
$D_{\mathrm{pos}}$ (m), and quaternion geodesic error $D_{\mathrm{ori}}$ (rad).
Errors average 2\,s after 4\,s settling.
RoboDuet and ODYSSEY values are quoted from their
original platforms.
Ours records 0.1122 versus 0.0986\,m in position and 0.4608 versus
0.4592\,rad in orientation. These values indicate similar end-effector
tracking during base motion.

\subsection{Sim-to-real deployment}
\label{sec:sim2real}
\compactparagraph{Physical tasks.}
Floor Fetch, Stair Carry, and Fruit Pick use 20 rollouts per task and
shared low-level controllers (Fig.~\ref{fig:realworld-demo}, top). They cover
floor retrieval, stair traversal, and fruit picking while the robot stands on steps.

{\widowpenalties 3 10000 10000 0
Our policy succeeds in 16/20, 15/20, and 17/20 trials, totaling
48/60 (80.0\%) versus 33/60 (55.0\%) for MolmoAct2
(Table~\ref{tab:realworld-tasks}). The SR gains are 10 percentage points
on Floor Fetch, 30 on Stair Carry, and 35 on Fruit Pick.

The larger gains on the two stair tasks suggest that terrain cues
help align body placement and arm motion while carrying an object
or picking fruit on steps.
\par}

\compactparagraph{Failure analysis.}
Real-world baseline rollouts show four recurring failures
(Fig.~\ref{fig:realworld-demo}, bottom): missed grasp, object drop,
placement offset, and robot fall. These expose errors in contact accuracy,
object retention during transport, and support during terrain traversal
and concurrent arm motion.

\suppressfloats[t]
\ifdefined\motortablesplaced\else
\input{tables/motor_summary}
\fi

%% file: figures/lidar_reconstruction.tex
\begin{figure}[t]
 \centering
 \includegraphics[width=\columnwidth]{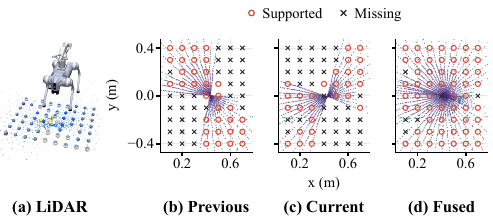}
 \caption{\textbf{Real-LiDAR reconstruction.}
 Recorded sensing (a) and consecutive-scan previews (b,c), with
 pose-aligned fusion over 130\,ms (d). Supported height queries increase
 from 32 and 27 to 57 of 63 after fusion, filling gaps in the local terrain height map.}
 \label{fig:lidar-heightmap}
\end{figure}

%% file: figures/experiment_panels.tex
\begin{figure}[t]
 \centering
  \includegraphics[width=\linewidth]{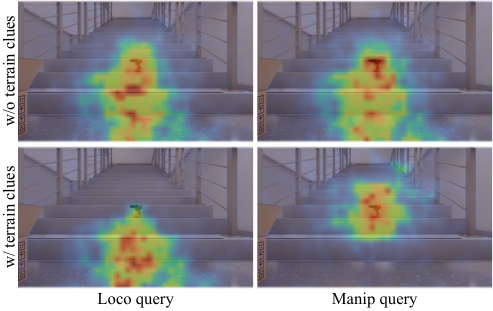}
  \caption{\textbf{Attention maps.}
  Terrain clues direct locomotion-query attention toward support geometry
  and manipulation-query attention toward the object interaction region
  during manipulation.}
 \label{fig:query-attention}
 \par\medskip
 \begingroup
  \def\ablationpanel{}
  \input{tables/quadarmbench_ablation}
 \endgroup
\end{figure}

%% file: tables/quadarmbench_ablation.tex
\ifdefined\ablationpanel
\captionsetup{type=table}
\else
\begin{table}[t]
\fi
\centering
\caption{\textbf{Module ablations.} Category-macro PS/SR (\%).
Data, backbone, horizon, motor, and evaluation protocol are shared.}
\label{tab:ablation}
\begingroup\small
\setlength{\tabcolsep}{3pt}
\renewcommand{\arraystretch}{1.08}
\begin{tabular*}{\columnwidth}{@{\extracolsep{\fill}}lcccc@{}}
\toprule
\multirow{2}{*}{Variant}
 & \multicolumn{2}{c}{Level-ground}
 & \multicolumn{2}{c}{Uneven-terrain}\\
\cmidrule(lr){2-3}\cmidrule(lr){4-5}
 & PS & SR & PS & SR\\
\midrule
\textbf{Full (LMTC)} & \textbf{78.2} & \textbf{68.4} & \textbf{64.2} & \textbf{53.2}\\
LTC & 76.2 & 66.4 & 61.0 & 50.1\\
w/o terrain clues & 69.1 & 56.7 & 35.3 & 21.5\\
Fixed terrain region & 64.5 & 52.1 & 47.8 & 35.6\\
State-independent Queries & 59.8 & 48.9 & 43.0 & 31.4\\
w/o Cross-Expert Attention & 52.7 & 40.6 & 36.1 & 23.8\\
\bottomrule
\end{tabular*}
\endgroup
\ifdefined\ablationpanel\else
\end{table}
\fi

%% file: figures/realworld_demo.tex
\begin{figure}[t]
 \centering
 \includegraphics[width=\linewidth]{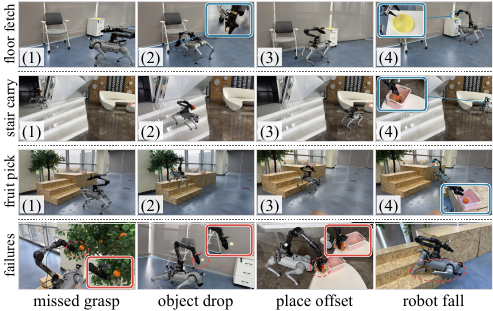}
 \caption{\textbf{Real-world demonstrations.}
 Top three rows: floor fetch, stair carry, and fruit pick.
 Bottom row: missed grasp, object drop, place offset, and robot fall.
 Insets show details.}
 \label{fig:realworld-demo}
 \par\medskip
 \begingroup
  \def\deploymentpanel{}
  \captionsetup{type=table}
  \input{tables/realworld_tasks}
 \endgroup
\end{figure}

%% file: tables/realworld_tasks.tex
\ifdefined\deploymentpanel\else
\begin{table}[t]
\fi
\centering
\caption{\textbf{Real-world task evaluation.} Successes over
20 rollouts per task (60 overall), with shared low-level controllers.}
\label{tab:realworld-tasks}
\begingroup\small
\setlength{\tabcolsep}{2pt}
\renewcommand{\arraystretch}{1.08}
\begin{tabular*}{\columnwidth}{@{\extracolsep{\fill}}lcccc@{}}
\toprule
Method & Floor Fetch & Stair Carry & Fruit Pick & Overall\\
\midrule
$\pi_{0.5}$~\cite{pi05} & 10/20 & 5/20 & 7/20 & 22/60\\
GR00T N1.7~\cite{grootn17} & 11/20 & 6/20 & 8/20 & 25/60\\
LingBot-VLA~\cite{lingbotvla2} & 13/20 & 8/20 & 10/20 & 31/60\\
MolmoAct2~\cite{molmoact2} & 14/20 & 9/20 & 10/20 & 33/60\\
\midrule
\textbf{Ours} & \textbf{16/20} & \textbf{15/20} & \textbf{17/20} & \textbf{48/60}\\
\bottomrule
\end{tabular*}
\endgroup
\ifdefined\deploymentpanel\else
\end{table}
\fi

%% file: figures/rl_factorial.tex
\setcounter{dbltopnumber}{2}
\begin{figure*}[t]
 \centering
 \includegraphics[width=\textwidth]{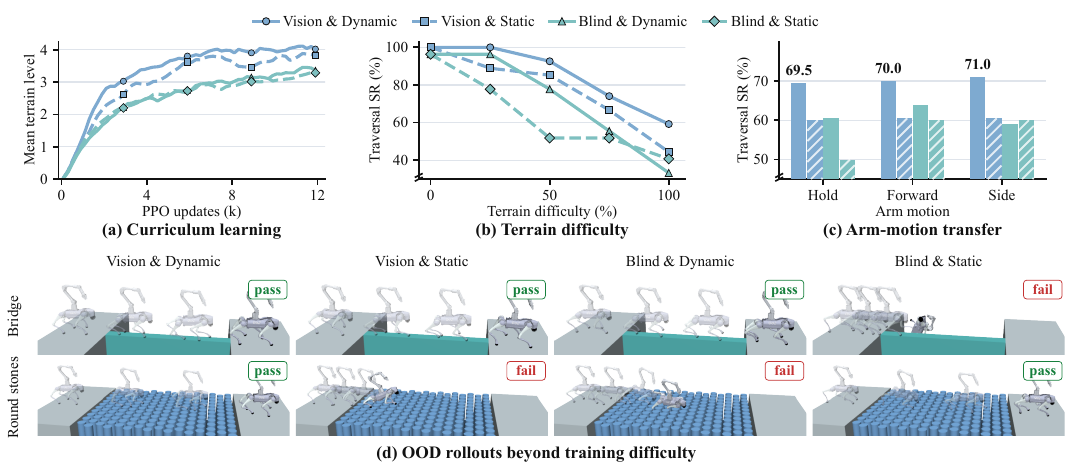}
 \caption{\textbf{Terrain sensing and arm-motion training.}
 (a--c) Vision/Blind terrain input and Dynamic/Static arm training:
 curriculum learning (a), terrain robustness (b), and arm-motion transfer
 (c; 200 paired cases per setting and motion).
 (d) Out-of-distribution terrain tests on bridges and round stones beyond training difficulty;
 tags indicate pass/fail under the four terrain-input and arm-training settings.}
 \label{fig:rl-factorial}
\end{figure*}

%% file: tables/deployment_results.tex
\setcounter{topnumber}{1}
\setcounter{table}{4}
\input{tables/motor_tracking}
\input{tables/motor_summary}

%% file: tables/motor_tracking.tex
\ifdefined\deploymentpanel\else
\begin{table}[t]
\fi
\centering
\caption{\textbf{Motor tracking comparison} ($\times10^{-2}$, $\downarrow$).
Base and end-effector errors in stand-still and moving conditions~\cite{roboduet,odyssey}.}
\label{tab:motor-tracking}
\begingroup\small
\setlength{\tabcolsep}{1pt}
\renewcommand{\arraystretch}{1.08}
\begin{tabular*}{\columnwidth}{@{\extracolsep{\fill}}lccc@{\hspace{5pt}}ccc@{}}
\toprule
\multirow{2}{*}{Metric}
 & \multicolumn{3}{c}{Stand still} & \multicolumn{3}{c}{Move}\\
\cmidrule(lr){2-4}\cmidrule(lr){5-7}
 & RoboDuet & ODYSSEY & Ours & RoboDuet & ODYSSEY & Ours\\
\midrule
$e_x$ & 0.32 & \textbf{0.08} & 0.16 & 9.70 & 0.36 & \textbf{0.28}\\
$e_y$ & 0.34 & 2.69 & \textbf{0.21} & 15.42 & 2.31 & \textbf{1.84}\\
$e_\omega$ & 0.32 & 0.26 & \textbf{0.19} & 60.59 & \textbf{0.79} & 0.86\\
$D_{\mathrm{pos}}$ & \textbf{11.08} & 11.48 & 11.22 & 10.75 & 10.57 & \textbf{9.86}\\
$D_{\mathrm{ori}}$ & 47.14 & 46.93 & \textbf{46.08} & 47.53 & 47.15 & \textbf{45.92}\\
\bottomrule
\end{tabular*}
\endgroup
\ifdefined\deploymentpanel\else
\end{table}
\fi

%% file: tables/motor_summary.tex
\ifdefined\deploymentpanel
\captionsetup{type=table}
\else
\begin{table}[t]
\fi
\centering
\caption{\textbf{Four-setting motor evaluation.} SR (\%), mean$\pm$SD
across three motor-training seeds.
V/B: Vision/Blind terrain input; D/S: Dynamic/Static arm motion
during motor-policy training.}
\label{tab:motor-summary}
\begingroup\small
\newcommand{\motorstat}[2]{#1{\normalfont\footnotesize\color{black!65}\,$\pm$\,#2}}
\setlength{\tabcolsep}{3pt}
\renewcommand{\arraystretch}{1.04}
\begin{tabular*}{\columnwidth}{@{\extracolsep{\fill}}lrrrr@{}}
\toprule
Arm-motion & VD & VS & BD & BS\\
\midrule
Traverse & \motorstat{\textbf{85.0}}{0.1} & \motorstat{79.0}{0.2} & \motorstat{72.5}{3.3} & \motorstat{63.0}{4.2}\\
Forward & \motorstat{\textbf{70.0}}{1.7} & \motorstat{60.5}{2.6} & \motorstat{64.0}{4.2} & \motorstat{60.0}{5.6}\\
Side & \motorstat{\textbf{71.0}}{4.0} & \motorstat{60.5}{2.6} & \motorstat{59.0}{4.9} & \motorstat{60.0}{1.6}\\
\bottomrule
\end{tabular*}
\endgroup
\ifdefined\deploymentpanel\else
\end{table}
\fi

%% file: sec/5_discussion.tex
\section{Conclusion}
We presented Cross-Terrain VLA for quadrupedal mobile manipulation
with adaptive terrain clues, coupled action experts, and terrain-curriculum RL.
QuadArmBench covers 86 tasks across eight embodiments, with larger gains
on uneven terrain and step-related physical tasks.
Ablations support adaptive terrain extraction, cross-expert communication,
and arm-aware control. Terrain context and action exchange align body
placement and arm motion across task-action generation and motor tracking.
Reliable deployment requires precise grasping and placement, secure
retention, and stable support during terrain transitions.